\documentclass[letterpaper]{article} 
\usepackage{aaai2027}  
\usepackage[hyphens]{url}  
\usepackage{graphicx} 
\usepackage{natbib}  
\usepackage{caption} 
\usepackage{amssymb}
\usepackage{subcaption}

\usepackage{paralist}
\usepackage{graphicx}
\usepackage{enumitem}
\usepackage{multirow}

\usepackage[table]{xcolor}
\definecolor{rowbase}{RGB}{242,242,242} 
\definecolor{rowrag}{RGB}{224,238,250}  
\definecolor{rowft}{RGB}{228,244,228}   
\definecolor{rowmem}{RGB}{241,231,247}  
\definecolor{rowours}{RGB}{255,246,212} 

\usepackage{algorithm}
\usepackage{algorithmic}
\usepackage{adjustbox}
\usepackage{booktabs}
\usepackage[table]{xcolor}
\usepackage{amsmath}
\usepackage{newfloat}
\usepackage{listings}
\DeclareCaptionStyle{ruled}{labelfont=normalfont,labelsep=colon,strut=off} 
\floatstyle{ruled}
\newfloat{listing}{tb}{lst}{}
\floatname{listing}{Listing}

\usepackage{booktabs}

\title{Identify Then Generate: Curriculum Reinforcement Learning with Preference Utility Gain for Personalized Text Generation}
\author{
    Hao Liu\textsuperscript{\rm 1},
    Min Hou\textsuperscript{\rm 1},
    Le Wu\textsuperscript{\rm 1,2}\corresponding,
    Yuxin Liao\textsuperscript{\rm 1},
    Yangyang Dong\textsuperscript{\rm 1},
    Han Wu\textsuperscript{\rm 1},
    Qiuyu Li\textsuperscript{\rm 1}
}

\affiliations{
    \textsuperscript{\rm 1}School of Computer Science and Information Engineering, Hefei University of Technology\\
    \textsuperscript{\rm 2}Institute of Dataspace, Hefei Comprehensive National Science Center\\
    haoliu0723@gmail.com, hmhoumin@gmail.com, lewu.ustc@gmail.com,\\
    yuxinliao314@gmail.com, dseasdong@gmail.com, ustcwuhan@gmail.com, liqiuyu816@gmail.com
}

\begin{document}

\maketitle

\begin{abstract}
Personalized text generation requires large language models (LLMs) to produce responses that reflect individual users' preferences, which are typically inferred from their historical interactions. Prevailing approaches retrieve records that are semantically relevant to the query and condition generation on them, implicitly assuming that relevance implies usefulness. However, our empirical analysis reveals that this assumption often does not hold: records that closely match the query may contribute little to, or even degrade, the generated response, while less similar ones can be highly informative. Moreover, usefulness is not additive, as records that are individually helpful may become redundant or even conflicting when combined. These phenomena highlight the need to learn preference identification from generation quality, rather than delegating it to similarity matching. To this end, we propose Identify-Then-Generate (ITG), a curriculum reinforcement learning framework that teaches the LLM itself to identify useful preferences before generating. ITG organizes user history into coherent preference units and introduces Preference Utility Gain, which measures how much a combination of units moves the response toward what the user expects. Guided by this signal, ITG first learns to identify useful preferences and then learns to generate conditioned on them. Extensive experiments on the LaMP benchmark show that ITG consistently achieves state-of-the-art performance across diverse personalization tasks.
\end{abstract}
\begin{links}
    \link{Code}{https://github.com/Estadio-c/ITG}
\end{links}

\section{Introduction}

As large language models (LLMs)~\cite{survey1,survey2} become increasingly used in daily applications, personalization is essential for aligning their responses with individual users' preferences~\cite{aaai,leiguo2}. The common solution is retrieval-based personalization: given a user query, the system retrieves a subset of the user's past interactions and appends them to the prompt, while the LLM itself remains unchanged. Existing work~\cite{yuwang1} follows two directions. One retrieves directly from raw user histories by training embedding-based retrievers to find records that are semantically relevant to the query~\cite{RAG1,RAG2,ROPG,CFRAG}. The other organizes user histories into structured or hierarchical memories and retrieves entries from that memory at generation time~\cite{memweaver,Memory-r1}. In both cases, the core decision of what to use for personalization is made by an external module optimized for query-history similarity, whereas the final objective is generation quality~\cite{one4all1,one4all2}. Because this selection step lies outside the LLM and receives no supervision from the final response, the model never learns which parts of the history are genuinely useful, and remains a passive consumer of retrieved context rather than an active reasoner over the user's own preferences.

\begin{figure}[t]
    \centering
    \includegraphics[width=\columnwidth]{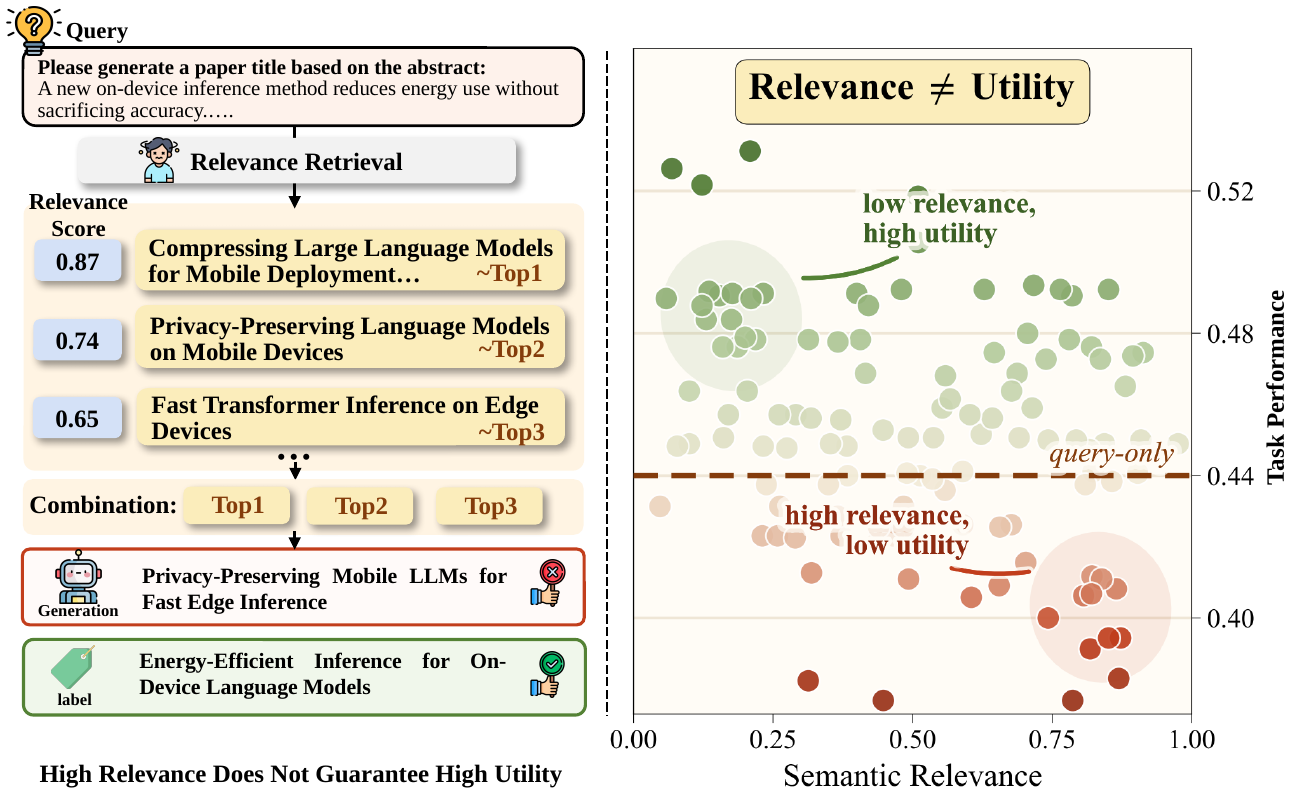}
    \caption{Left: the retrieval-based paradigm. Right: Relationship between relevance and task performance on LaMP-5.}
    \label{fig:motivation}
\end{figure}

Reinforcement learning~\cite{yuwang2,leiguo1} offers a natural way to close this gap, since it optimizes decisions according to the reward that the final generated response earns~\cite{DPO,GRPO}. Applying it to retrieval-based personalization, however, is nontrivial. 
In this setting, reinforcement learning would need to optimize not only how the model generates a response, but also which pieces of user history it chooses to condition on. This requires a reward signal for the identification action itself, rather than only for the final response. The most obvious reward is query-history relevance, but it is insufficient: we find that relevance cannot be used as a reliable reward. As shown in Figure~\ref{fig:motivation}, semantic closeness does not imply utility for generation~\cite{value1}, so selecting records merely because they look similar to the query introduces context that is on topic yet unhelpful for capturing the user's actual intent. 
Even if the utility of each individual record could be estimated, personalization usually conditions on a set of records rather than a single one, and the utility of a set is not the sum of its parts: records that are individually helpful may become redundant or even conflicting when placed together, degrading the resulting context~\cite{value2,recent}. A reliable training signal must therefore evaluate the joint effect of the selected history on the final response, rather than relying on similarity scores or record-level values.

To provide such a signal, we introduce Preference Utility Gain, which measures how much a
selected combination of preferences brings the generated response closer to what the user
actually expects. Rather than asking whether a unit is similar to the query, it asks whether
the unit actually helps, directly bridging retrieval relevance and generation utility while
allowing combinations to be evaluated as a whole. Building on this signal, we propose
Identify-Then-Generate (\textsc{ITG}), a curriculum reinforcement learning framework for
personalized text generation. \textsc{ITG} first reorganizes each user's history into
preference units, each summarizing a coherent aspect of the user's preferences and thus more
stable than isolated history records. It then learns in two stages: identification is trained
first, with the offline gain as a clean reward and no response generated; generation is then
unlocked, and both are optimized under a live task reward. This decoupling is what separates
\textsc{ITG} from conventional retrieval-based pipelines, where a misleading record inserted
into the prompt is an upstream decision the frozen LLM cannot revisit, and a poor response
leaves it ambiguous whether the wrong history was selected or the right history was used
badly. \textsc{ITG} instead holds identification and generation separately accountable, each
under its own learning signal. Our contributions are as follows:

\begin{itemize}
    \item At the paradigm level, we propose \textsc{ITG}, which turns the LLM from a passive consumer of retrieved context into an active participant in personalization.
    \item At the mechanism level, we introduce Preference Utility Gain, an offline value signal that measures the joint utility of a combination of preference units by its actual effect on generation quality.
    \item At the training level, we design a two-stage curriculum reinforcement learning framework that decouples preference identification from personalized generation, achieving strong performance on the LaMP benchmark.
\end{itemize}

\section{Methodology}
\subsection{Problem Formulation}
\label{sec:problem}

Let $\mathcal{U} = \{u_1, u_2, \ldots, u_M\}$ denote the set of users, where $M$
is the total number of users. Each user $u \in \mathcal{U}$ is associated with a
chronologically ordered history $\mathcal{H}_u = [d_1, d_2, \ldots, d_{N_u}]$,
consisting of $N_u$ documents that the user has previously authored or interacted
with. The personalized text generation dataset is defined as
$\mathcal{D} = \{(u, q, y)_i\}_{i=1}^{|\mathcal{D}|}$, where $q$ is a query issued
by user $u$ and $y$ is the corresponding ground-truth response.

Given a query $q$ from user $u$, the goal of personalized text generation is to
produce a response that aligns with the user's preferences as reflected in the
history $\mathcal{H}_u$. Formally, the generation process is defined as
\begin{equation}
\hat{y} = \arg\max_{y'} \; p(y' \mid q, \mathcal{H}_u; \theta),
\label{eq:gen-goal}
\end{equation}
where $\theta$ denotes the parameters of the LLM and $\hat{y}$ is the generated
response expected to match the target output $y$.

\begin{figure*}[t]
    \centering
    \includegraphics[width=\textwidth]{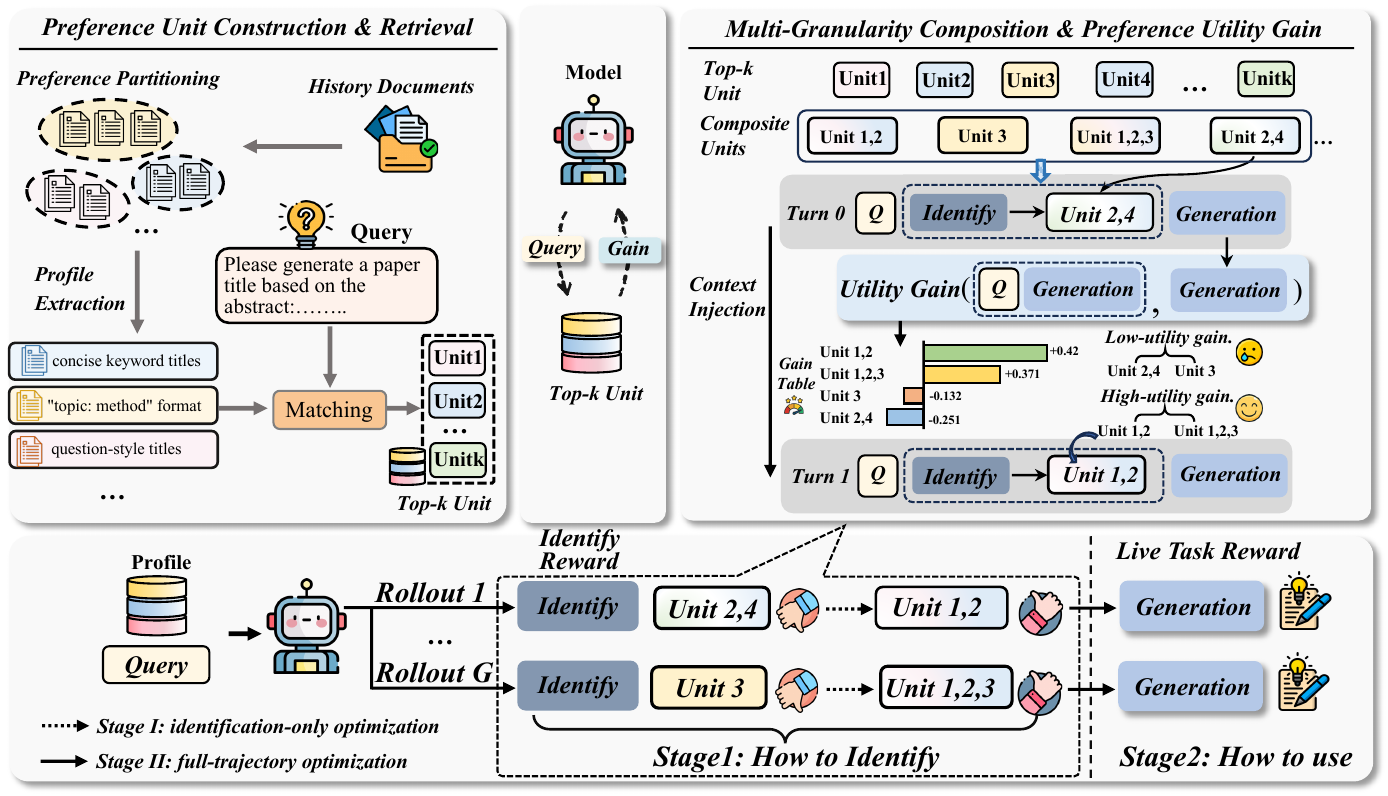}
    \caption{Overview of \textsc{ITG}. The user history is reorganized into multi-granularity preference units, each scored offline by its preference utility gain; a decoupled two-stage RL curriculum then learns to identify the most useful unit (Stage~I) and generate on top of it (Stage~II).}
    \label{fig:framework}
\end{figure*}

\subsection{Overview}
\label{sec:overview}
The core idea of \textsc{ITG} is to let the LLM itself identify which preferences in a user's history are most useful for a given query, and then generate a response conditioned on them. As illustrated in Figure~\ref{fig:framework}, it consists of three components. First, we reorganize the raw history into a multi-granularity preference profile, in which elementary units summarize coherent modes of user preference and composite units combine them (Section~\ref{sec:profile}). Second, each query--unit pair is scored offline by its Preference Utility Gain, i.e., the improvement the unit brings to a reference model's response over a preference-free baseline (Section~\ref{sec:gain}). Finally, a two-stage curriculum (Section~\ref{sec:rl}) first trains identification with this offline signal alone (Stage~I), and then jointly optimizes identification and generation under a task-level reward (Stage~II).

\subsection{Multi-Granularity Preference Profile Construction}
\label{sec:profile}

To give the model a structured view of a user's history, we reorganize $\mathcal{H}_u$ into a
multi-granularity preference profile.

\paragraph{Preference units.}
We first partition the historical interactions available before the query into a set of coherent preference units, each grouping documents that reflect a distinct
mode of user preference. Rather than fixing the number of partitions in advance,
we delegate this abstraction to a capable LLM, which adaptively decides how many
units the history decomposes into and then produces a concise natural-language
summary for each:
\begin{equation}
\{(\mathcal{C}_m,\, s_m)\}_{m=1}^{K_u} = \mathrm{LLM}_{\text{part}}(\mathcal{H}_u),
\label{eq:profile}
\end{equation}
where $\mathcal{C}_m$ is the $m$-th unit, $K_u$ is determined adaptively per user,
and $s_m$ abstracts away surface details while preserving the preference signal.
Crucially, this partition is query-agnostic and reused across a user's queries; it is built only from the pre-query history provided in the official split, so no future interaction enters the profile.

\paragraph{Query-conditioned retrieval.}
Given a query $q$, we retrieve the units relevant to it by matching against their
summaries rather than their raw documents: each summary $s_m$ is embedded once and
scored against the query embedding, and the top-$k$ units by similarity are
selected as candidates. Operating retrieval at the level of unit summaries, rather
than over the discrete documents in $\mathcal{H}_u$, lets a single similarity
score speak for a whole mode of preference and keeps the candidate set compact.

\paragraph{Multi-granularity profile.}
Let $\mathcal{R}_u^{(q)}$ be the top-$k$ elementary units retrieved for $q$.
Since a query may resonate with several modes of preference at once, we further
form composite units, each concatenating the summaries of a subset of
$\mathcal{R}_u^{(q)}$ into a single coarser unit, so that the model can explore
the actual gain of different combinations rather than being confined to
individual units. The elementary units and these composites together constitute
the multi-granularity preference profile $\mathcal{S}_u^{(q)}$, which serves as
the structured substrate for the subsequent stages.

\subsection{Preference Utility Gain}
\label{sec:gain}

With the multi-granularity preference profile $\mathcal{S}_u^{(q)}$ constructed in Section~\ref{sec:profile}, a central question remains: not every preference unit in this profile is equally informative for answering a given query, and the model needs a principled signal that tells, for each query, which unit actually moves the response closer to what the user expects. To this end, we introduce the notion of \emph{preference utility gain}, which quantifies the contribution of a preference unit to personalized generation by directly measuring its effect on the quality of the produced response.

\paragraph{Probing a unit's effect.}
To measure a preference unit's effect, we expose a fixed reference model $\pi_{\mathrm{base}}$ to the unit and observe how its response changes. For a query $q$ from user $u$ and a unit $c \in \mathcal{S}_u^{(q)}$, we form a personalization prompt $q \oplus c$ that presents $c$ alongside $q$:
\begin{center}
\fbox{
\begin{minipage}{0.92\linewidth}
\small
\textcolor{blue!70!black}{\textbf{Query:}} \textcolor{teal!60!black}{$q$}\\[3pt]
\textcolor{blue!70!black}{\textbf{User preference unit:}} \textcolor{purple!70!black}{$c$}\\[3pt]
\textcolor{blue!70!black}{\textbf{Instruction:}} Based on the preference unit above, respond to the query in a way that aligns with the user.
\end{minipage}
}
\end{center}
We write $\pi_{\mathrm{base}}(q \oplus c)$ for the response under this prompt, and $\pi_{\mathrm{base}}(q)$ for the preference-free response obtained by dropping the unit block, so that any change in quality is attributable to $c$ alone.

\paragraph{Preference Utility Gain.}
Let $\mathcal{M}(\hat{y}, y) \in \mathbb{R}$ score a response $\hat{y}$ against the ground truth $y$ (from the training split only), with higher meaning closer alignment; following each task's convention, $\mathcal{M}$ is accuracy for classification, negative MAE for ordinal ratings, or ROUGE-L for open-ended generation~\citep{rouge}. The preference utility gain of $c$ for $q$ is the increment it brings over the preference-free baseline:
\begin{equation}
\Delta(q, c) \;=\; \mathcal{M}\!\left(\pi_{\mathrm{base}}(q \oplus c),\, y\right) \;-\; \mathcal{M}\!\left(\pi_{\mathrm{base}}(q),\, y\right).
\label{eq:gain}
\end{equation}
It is positive when $c$ steers generation toward a response more faithful to the user, and non-positive when $c$ fails to help or distracts the model. Because $\mathcal{M}$ depends on both $q$ and $y$, the same unit can carry a large gain under one query and none under another.

\paragraph{Why this signal.}
Unlike surface similarity to the user's history, $\Delta(q,c)$ scores a unit by its actual effect on response quality, directly targeting the relevance--utility gap raised in the introduction. Each $(q,c)$ gain is computed once offline and stored in an external lookup table, enabling efficient retrieval with negligible overhead during training. Importantly, all ground-truth responses used to compute the utility gains for training come exclusively from the training split; validation and test labels are never used in this process.

\subsection{Decoupled Two-Stage Curriculum Reinforcement Learning}
\label{sec:rl}

Equipped with the multi-granularity preference profile $\mathcal{S}_u^{(q)}$ and the preference utility gain $\Delta(q, c)$ associated with each preference unit, we now train the model to (i) determine, on its own, which preferences are most informative for the current query and (ii) generate a response that genuinely capitalizes on them. A naive end-to-end approach that ties both competencies to a single outcome reward conflates the two: when the response falls short, it is unclear whether the model settled on the wrong preferences or fixed on the right ones but failed to use them well. We therefore organize learning into a two-stage curriculum that first grounds preference identification in the clean, offline gain signal from Section~\ref{sec:gain}, and then jointly refines identification and utilization under a live, task-grounded reward.

\paragraph{MDP formulation.}
We cast personalized generation as a two-step Markov decision process in which a
single policy $\pi_\theta$ acts sequentially, so that identification and
generation can be evaluated as distinct yet linked decisions. Given an instance
$(u, q, y) \in \mathcal{D}$, the initial state $s_0 = (u, q, \mathcal{S}_u^{(q)})$
exposes $\pi_\theta$ to the query and the user's profile. In the first step, the
policy commits to the preference it deems most informative, emitting an
identification action $a_1 = \hat{c} \sim \pi_\theta(\cdot \mid s_0)$, which
transitions the process to the augmented state $s_1 = (s_0, \hat{c})$. In the
second step, it emits a generation action
$a_2 = \hat{y} \sim \pi_\theta(\cdot \mid s_1)$ to produce the personalized
response. Each action is autoregressively unrolled as a token sequence under
$\pi_\theta$, and the trajectory $\tau = (s_0, a_1, s_1, a_2)$ factorizes as
\begin{equation}
P(\tau \mid \pi_\theta) \;=\; \pi_\theta(a_1 \mid s_0)\,\cdot\,\pi_\theta(a_2 \mid s_1).
\label{eq:traj}
\end{equation}
This cleanly separates the two competencies into two decision steps that share a
single policy: the two stages of our curriculum supervise these steps in turn,
the first training identification alone and the second building on it to jointly
train both under the deployment objective.

\paragraph{Stage I: Offline cold-start for preference identification.}
The first stage focuses exclusively on the identification step. Without unrolling
any generation, the policy autoregressively emits $\hat{c}$ as a sequence of unit
indices---pointing to a single elementary unit or to a composite of several---and
its reward is the preference utility gain of the indexed preference, read directly from the
precomputed offline table:
\begin{equation}
\hat{c}_i \;\sim\; \pi_\theta(\cdot \mid s_0), \qquad
r^{\mathrm{I}}(q, \hat{c}_i) \;=\; \Delta(q, \hat{c}_i).
\label{eq:stage1-reward}
\end{equation}
Because $\hat{c}_i$ is a compact index sequence, its gain $\Delta(q, \hat{c}_i)$
is retrieved in $O(1)$ from the table rather than obtained by generating and
scoring a response; every rollout in a group is therefore assigned a reward
instantly, making the signal dense over the discrete identification space. Since
$\Delta$ is computed offline against the ground truth $y$ under a fixed reference
model, this reward is also decoupled from generation noise and stable throughout
training. We optimize $\pi_\theta$ with a GRPO-style objective: for each query, a
group of $G$ identification rollouts $\{\hat{c}_i\}_{i=1}^{G}$ is sampled, spanning
both single units and composites, and their utility gains are converted into
group-normalized advantages $\hat{A}^{\mathrm{I}}_i$. The training objective is
\begin{equation}
\begin{aligned}
\mathcal{J}_{\mathrm{I}}(\theta) \;=\;& \mathbb{E}\!\left[\frac{1}{G}\sum_{i=1}^{G} \min\!\big(\rho_i\, \hat{A}^{\mathrm{I}}_i,\; \mathrm{clip}(\rho_i, 1\!-\!\epsilon, 1\!+\!\epsilon)\, \hat{A}^{\mathrm{I}}_i\big)\right] \\
& -\, \beta\, \mathbb{D}_{\mathrm{KL}}\!\left(\pi_\theta \,\|\, \pi_{\mathrm{ref}}\right),
\end{aligned}
\label{eq:stage1-obj}
\end{equation}
where $\rho_i = \pi_\theta(\hat{c}_i \mid s_0) / \pi_{\theta_{\mathrm{old}}}(\hat{c}_i \mid s_0)$ is the importance-sampling ratio over the identification tokens, and the expectation is taken over $(u,q,y) \sim \mathcal{D}$ and $\{\hat{c}_i\} \sim \pi_{\theta_{\mathrm{old}}}$. Gradients are propagated only through the tokens that constitute the identification decision, so the cold start is fully insulated from generation variance. Stage I thus learns to identify useful preferences for different queries, rather than memorizing mappings between training queries and units.

\paragraph{Stage II: Joint refinement under live task reward.}
Stage II builds on the identification capability acquired in Stage I and brings
generation into the loop. The preference utility gain $\Delta(q, c)$ is by construction tied
to the reference model, so a preference that benefits the reference need not be
the most useful one for the policy being trained, whose behavior shifts as
training progresses. To close this gap, Stage II unrolls the full two-step
trajectory $\tau = (s_0, \hat{c}, s_1, \hat{y})$ from the Stage~I policy and
supervises it with a live task-level reward against the user's ground truth:
\begin{equation}
r^{\mathrm{II}}(q, \hat{c}, \hat{y}) \;=\; \mathcal{M}(\hat{y},\, y),
\label{eq:stage2-reward}
\end{equation}
where $\mathcal{M}$ is the same task metric introduced in Section~\ref{sec:gain},
now evaluated under the current policy rather than against a fixed reference.
Because the trajectory is generated autoregressively, its log-probability, and
hence the policy gradient, decomposes over the two decision steps:
\begin{equation}
\nabla_\theta \log \pi_\theta(\tau)
\;=\;
\underbrace{\nabla_\theta \log \pi_\theta(\hat{c}\mid s_0)}_{\text{identification}}
\;+\;
\underbrace{\nabla_\theta \log \pi_\theta(\hat{y}\mid s_1)}_{\text{generation}}.
\label{eq:stage2-grad}
\end{equation}
Unlike Stage~I, whose gradient flows only through the identification term, Stage~II
propagates through both. Since identification has already been anchored in Stage~I,
the generation term now carries the primary learning load: the policy devotes its
capacity to learning \emph{how to use} the committed preference, while the
identification term is only gently recalibrated, drifting from what the reference
model would have preferred toward what the current policy can actually exploit. We
optimize this with the same GRPO-style objective:
\begin{equation}
\begin{aligned}
\mathcal{J}_{\mathrm{II}}(\theta) \;=\;& \mathbb{E}\!\left[\frac{1}{G}\sum_{i=1}^{G} \min\!\big(\rho_i\, \hat{A}^{\mathrm{II}}_i,\; \mathrm{clip}(\rho_i, 1\!-\!\epsilon, 1\!+\!\epsilon)\, \hat{A}^{\mathrm{II}}_i\big)\right] \\
& -\, \beta\, \mathbb{D}_{\mathrm{KL}}\!\left(\pi_\theta \,\|\, \pi_{\mathrm{ref}}\right),
\end{aligned}
\label{eq:stage2-obj}
\end{equation}
where $\hat{A}^{\mathrm{II}}_i$ is the group-normalized advantage of
$r^{\mathrm{II}}(q, \hat{c}_i, \hat{y}_i)$ and $\rho_i$ is now the
importance-sampling ratio over the full trajectory tokens. Initializing
$\pi_\theta$ from the Stage~I policy is essential: it lets Stage~II inherit a
structurally sound identification behavior and devote its capacity to learning how
to make full use of the committed preference.

\section{Experiments}

\subsection{Experimental Settings}
\noindent$\bullet$ \textbf{Datasets.}
We evaluate our approach on the Language Model Personalization (LaMP) benchmark \cite{lamp}, a widely used suite for personalized text generation. LaMP originally defines seven tasks; since the data for LaMP-6 (Personalized Email Subject Generation) is not publicly released, we report on the remaining six, which span a range of personalization settings. Two are classification tasks, LaMP-1 (Personalized Citation Identification) and LaMP-2 (Personalized Movie Tagging); one is a rating prediction task, LaMP-3 (Personalized Product Rating), whose target is a star rating from 1 to 5; and three are generation tasks, LaMP-4 (Personalized News Headline Generation), LaMP-5 (Personalized Scholarly Title Generation), and LaMP-7 (Personalized Tweet Paraphrasing). For all six tasks, we follow LaMP's official time-based splits without modification and construct each user profile using only historical records available before the corresponding evaluation interaction.

\noindent$\bullet$ \textbf{Evaluation Metrics.}
We follow the standard evaluation protocol adopted in prior work~\cite{CFRAG,memweaver} and adopt task-specific metrics according to the nature of each task. For the two classification tasks, LaMP-1 and LaMP-2, we report Accuracy and F1 score. LaMP-3 is cast as an ordinal rating-prediction task, for which we use mean absolute error (MAE) and mean squared error (MSE). The remaining tasks, LaMP-4, LaMP-5, and LaMP-7, are text generation tasks and are evaluated with ROUGE-1 and ROUGE-L~\cite{rouge}. 

\noindent$\bullet$ \textbf{Baselines.}
We compare our method against four groups of baselines. \textbf{Heuristic methods} select user history without training, including \textit{Random} and \textit{Recency}. \textbf{Retrieval-based methods} select relevant history through an external retriever and inject it into the prompt while keeping the LLM frozen, including \textit{BM25}~\cite{bm25}, \textit{BGE}~\cite{BGE}, \textit{ROPG}~\cite{ROPG}, \textit{CFRAG}~\cite{CFRAG}, and \textit{MemWeaver}~\cite{memweaver}. \textbf{Fine-tuning-based methods} instead adapt model parameters to imitate each user's style at the parameter level rather than through prompt-level selection, including \textit{OPPU}~\cite{OPPU} and \textit{PROPER}~\cite{proper}. \textbf{RL-based methods} use reinforcement learning to align generation with user preferences, including \textit{Memory-R1}~\cite{Memory-r1} and \textit{RAG-GRPO}~\cite{GRPO}.

\noindent$\bullet$ \textbf{Implementation Details.}
For all experiments, we adopt Qwen3-8B~\cite{qwen3} and Llama-3.1-8B-Instruct~\cite{llama3} as the backbone LLMs, and evaluate both our framework and all baselines under each backbone. For ITG, we use BGE-M3~\cite{BGE} for coarse recall. Before RL training, we apply an SFT warm-up to ensure format-compliant outputs. We use the evaluation code from CFRAG~\cite{CFRAG} for all methods to ensure fair comparison. All experiments are conducted on a server with 8 NVIDIA RTX PRO 6000 GPUs. We use vLLM\footnote{\url{https://github.com/vllm-project/vllm}} for batched accelerated inference across all methods. Further implementation details and training logs are available in the code repository linked above.

\subsection{Main Results}
\label{sec:main-results}

\begin{table*}[t]
\centering
\setlength{\abovecaptionskip}{4pt}
\setlength{\belowcaptionskip}{2pt}
\renewcommand{\arraystretch}{0.9}

\resizebox{\textwidth}{!}{%
\begin{tabular}{ll cc cc cc cc cc cc}
\toprule
\multirow{2}{*}{LLMs} & \multirow{2}{*}{Methods}
 & \multicolumn{2}{c}{LaMP-1} & \multicolumn{2}{c}{LaMP-2} & \multicolumn{2}{c}{LaMP-3}
 & \multicolumn{2}{c}{LaMP-4} & \multicolumn{2}{c}{LaMP-5} & \multicolumn{2}{c}{LaMP-7} \\
\cmidrule(lr){3-4}\cmidrule(lr){5-6}\cmidrule(lr){7-8}\cmidrule(lr){9-10}\cmidrule(lr){11-12}\cmidrule(lr){13-14}
 & & Acc.~$\uparrow$ & F1~$\uparrow$ & Acc.~$\uparrow$ & F1~$\uparrow$ & MAE~$\downarrow$ & MSE~$\downarrow$
   & R-1~$\uparrow$ & R-L~$\uparrow$ & R-1~$\uparrow$ & R-L~$\uparrow$ & R-1~$\uparrow$ & R-L~$\uparrow$ \\
\midrule
\multirow{12}{*}{Qwen3}
 & Random  & 0.5800 & 0.2900 & 0.3845 & 0.0256 & 0.3968 & 0.5433 & 0.1580 & 0.1269 & 0.4537 & 0.3984 & 0.4395 & 0.3738 \\
 & Recency & 0.6400 & 0.3200 & 0.3933 & 0.0262 & 0.3665 & 0.6064 & 0.1649 & 0.1424 & 0.4559 & 0.3959 & 0.4468 & 0.3794 \\
 & BM25    & 0.6476 & 0.3238 & 0.3879 & 0.0257 & 0.3515 & 0.5201 & 0.1645 & 0.1477 & 0.4584 & 0.3978 & 0.4555 & 0.3842 \\
 & BGE     & 0.6498 & 0.3249 & 0.3933 & 0.0262 & 0.3433 & 0.4900 & 0.1637 & 0.1466 & 0.4696 & 0.4059 & 0.4618 & 0.3902 \\
 & ROPG    & 0.6516 & 0.3258 & 0.4254 & 0.0278 & 0.3315 & 0.4734 & 0.1634 & 0.1457 & 0.4648 & 0.3998 & 0.4622 & 0.3929 \\
 & CFRAG   & 0.6566 & 0.3283 & 0.4400 & 0.0288 & 0.3266 & 0.4600 & 0.1678 & 0.1492 & 0.4698 & 0.4061 & 0.4646 & 0.3955 \\
 & RAG-GRPO   & 0.7215 & 0.3608 & 0.5287 & 0.0352 & 0.2709 & 0.3833 & 0.1950 & 0.1808 & 0.4887 & 0.4351 & 0.5534 & 0.4419 \\
 & OPPU & 0.7427 & 0.3714 & 0.5413 & 0.0361 & \underline{0.2529} & \underline{0.3395}& 0.2108 & 0.1874 & 0.5082 & 0.4461 & 0.5440 & 0.4442 \\
 & PROPER  & 0.7329 & 0.3665 & \underline{0.5582} & \underline{0.0372} & 0.2735 & 0.3684 & \underline{0.2284} & \underline{0.1914} & \underline{0.5120} & \underline{0.4491} & 0.5519 & \underline{0.4502} \\
 & Memory-R1 & \underline{0.7517} & \underline{0.3759} & 0.5456 & 0.0364 & 0.2637 & 0.3549 & 0.2019 & 0.1846 & 0.4938 & 0.4396 & \underline{0.5562} & 0.4471 \\
 & MemWeaver & 0.6733 & 0.3367 & 0.4633 & 0.0311 & 0.2800 & 0.3733 & 0.1724 & 0.1544 & 0.4757 & 0.4138 & 0.4792 & 0.4079 \\
 & \textbf{ITG} & \textbf{0.7987}$^{*}$ & \textbf{0.3994}$^{*}$ & \textbf{0.5730}$^{*}$ & \textbf{0.0382}$^{*}$ & \textbf{0.2180}$^{*}$ & \textbf{0.2612}$^{*}$ & \textbf{0.2390}$^{*}$ & \textbf{0.2160}$^{*}$ & \textbf{0.5323}$^{*}$ & \textbf{0.4798}$^{*}$ & \textbf{0.5811}$^{*}$ & \textbf{0.4990}$^{*}$ \\
\midrule
\multirow{12}{*}{Llama3.1}
 & Random  & 0.5233 & 0.2617 & 0.4300 & 0.0275 & 0.3300 & 0.4567 & 0.1451 & 0.1295 & 0.4451 & 0.3619 & 0.3204 & 0.2625 \\
 & Recency & 0.5500 & 0.2750 & 0.4431 & 0.0295 & 0.2914 & 0.3662 & 0.1658 & 0.1517 & 0.4513 & 0.4013 & 0.3294 & 0.2660 \\
 & BM25    & 0.5533 & 0.2767 & 0.4500 & 0.0301 & 0.2700 & 0.3366 & 0.1743 & 0.1604 & 0.4512 & 0.3882 & 0.3396 & 0.2729 \\
 & BGE     & 0.5602 & 0.2801 & 0.4583 & 0.0304 & 0.2733 & 0.3600 & 0.1713 & 0.1570 & 0.4560 & 0.3919 & 0.3236 & 0.2643 \\
 & ROPG    & 0.5894 & 0.2947 & 0.4662 & 0.0311 & 0.2694 & 0.3512 & 0.1798 & 0.1684 & 0.4578 & 0.3955 & 0.3304 & 0.2671 \\
 & CFRAG   & 0.6145 & 0.3073 & 0.4681 & 0.0312 & 0.2630 & 0.3451 & 0.1821 & 0.1702 & 0.4614 & 0.4013 & 0.3389 & 0.2781 \\
 & RAG-GRPO   & 0.7265 & 0.3633 & 0.5195 & 0.0346 & 0.2758 & 0.3219 & 0.1854 & 0.1731 & 0.4624 & 0.4086 & 0.5328 & 0.4437 \\
 & OPPU & \underline{0.7589} & \underline{0.3795}  & 0.5285 & 0.0352 & \underline{0.2502} & 0.3341 & 0.2291 & 0.2042 & \underline{0.5003} & \underline{0.4446} & 0.5624 & 0.4874 \\
 & PROPER  & 0.7432 & 0.3716 & \underline{0.5429} & \underline{0.0362} & 0.2658 & 0.3430 & \underline{0.2301} & \underline{0.2074} & 0.4926 & 0.4385 & \underline{0.5654} & \underline{0.4896} \\
 & Memory-R1 & 0.7339 & 0.3670 & 0.5356 & 0.0357 & 0.2579 & \underline{0.3102} & 0.2085 & 0.1923 & 0.4826 & 0.4203 & 0.5439 & 0.4695 \\
 & MemWeaver & 0.6533 & 0.3267 & 0.4733 & 0.0315 & 0.2533 & 0.3300 & 0.1899 & 0.1794 & 0.4718 & 0.4138 & 0.3581 & 0.2916 \\
 & \textbf{ITG} & \textbf{0.7921}$^{*}$ & \textbf{0.3961}$^{*}$ & \textbf{0.5762}$^{*}$ & \textbf{0.0384}$^{*}$ & \textbf{0.2213}$^{*}$ & \textbf{0.2904}$^{*}$ & \textbf{0.2595}$^{*}$ & \textbf{0.2363}$^{*}$ & \textbf{0.5285}$^{*}$ & \textbf{0.4802}$^{*}$ & \textbf{0.5904}$^{*}$ & \textbf{0.5215}$^{*}$ \\
\bottomrule
\end{tabular}%
}
\caption{Comparison of the performance of ITG with other approaches on the LaMP benchmark. $\uparrow$ indicates that a higher value is better, while $\downarrow$ indicates that a lower value is better. The best results are in bold and the second best are underlined. ``$*$'' indicates that the improvement over the best baseline is statistically significant. F1 follows the evaluation code of CFRAG~\cite{CFRAG} and scales inversely with the number of classes.}
\label{tab:lamp}
\end{table*}

\begin{table*}[t]
\centering
\renewcommand{\arraystretch}{0.9}
\resizebox{\textwidth}{!}{%
\begin{tabular}{ll cc cc cc cc cc cc}
\toprule
\multirow{2}{*}{Component} & \multirow{2}{*}{Configuration}
 & \multicolumn{2}{c}{LaMP-1} & \multicolumn{2}{c}{LaMP-2} & \multicolumn{2}{c}{LaMP-3}
 & \multicolumn{2}{c}{LaMP-4} & \multicolumn{2}{c}{LaMP-5} & \multicolumn{2}{c}{LaMP-7} \\
\cmidrule(lr){3-4}\cmidrule(lr){5-6}\cmidrule(lr){7-8}\cmidrule(lr){9-10}\cmidrule(lr){11-12}\cmidrule(lr){13-14}
 & & Acc.~$\uparrow$ & F1~$\uparrow$
   & Acc.~$\uparrow$ & F1~$\uparrow$
   & MAE~$\downarrow$ & MSE~$\downarrow$
   & R-1~$\uparrow$ & R-L~$\uparrow$
   & R-1~$\uparrow$ & R-L~$\uparrow$
   & R-1~$\uparrow$ & R-L~$\uparrow$ \\
\midrule
\shortstack[l]{Profile}
 & w/o Composite Units  & 0.7358 & 0.3679 & 0.5234 & 0.0349 & 0.2365 & 0.3127 & 0.2136 & 0.1895 & 0.5142 & 0.4559 & 0.5568 & 0.4562 \\
\midrule
\multirow{3}{*}{\shortstack[l]{Curriculum\\RL}}
 & w/ SFT Identification & 0.7429 & 0.3715 & 0.5226 & 0.0348 & 0.2645 & 0.3428 & 0.2036 & 0.1795 & 0.4971 & 0.4319 & 0.5458 & 0.4569 \\
 & w/o Offline Cold-Start & 0.7684 & 0.3842 & 0.5487 & 0.0366 & 0.2489 & 0.3211 & 0.2206 & 0.1974 & 0.5177 & 0.4553 & 0.5675 & 0.4735 \\
 & w/o Online Refinement  & 0.7659 & 0.3830 & 0.5564 & 0.0371 & 0.2548 & 0.3351 & 0.2277 & 0.2038 & 0.5204 & 0.4579 & 0.5724 & 0.4808 \\
 & w/o Curriculum         & 0.7621 & 0.3811 & 0.5508 & 0.0367 & 0.2615 & 0.3476 & 0.2245 & 0.1902 & 0.5179 & 0.4533 & 0.5628 & 0.4821 \\
\midrule
\textbf{Full Model} & \textbf{ITG}
 & \textbf{0.7987} & \textbf{0.3994}
   & \textbf{0.5730} & \textbf{0.0382}
   & \textbf{0.2180} & \textbf{0.2612}
   & \textbf{0.2390} & \textbf{0.2160}
   & \textbf{0.5323} & \textbf{0.4798}
   & \textbf{0.5811} & \textbf{0.4990} \\
\bottomrule
\end{tabular}%
}
\caption{Ablation study of ITG on the LaMP benchmark using Qwen3-8B. $\uparrow$ indicates that a higher value is better, while $\downarrow$ indicates that a lower value is better. R-1 and R-L denote ROUGE-1 and ROUGE-L, respectively. The best results are in bold.}
\label{tab:ablation}
\end{table*}

As presented in Table~\ref{tab:lamp}, ITG achieves the best performance on every metric across all LaMP tasks under both backbones, spanning classification, rating prediction, and open-ended generation. From the results, retrieval-based methods such as ROPG and CFRAG inject personalization signals by matching query relevance through an external embedder, and while they clearly surpass non-personalized baselines, they still fall well short of ITG, empirically confirming that a highly relevant profile does not necessarily yield the highest utility for generation. The fine-tuning-based methods OPPU and PROPER further outperform the retrieval-based ones, indicating that imitating a user's style at the parameter level achieves a stronger degree of personalization than prompt-level selection alone.

ITG surpasses both lines by departing from them in two respects: it scores each preference unit by its preference utility gain rather than surface similarity, suppressing relevant-but-unhelpful noise and capturing the non-additive interplay among units; and it trains the LLM itself to identify and exploit preferences, turning the model from a passive reader into an active participant in identification. Through the decoupled two-stage curriculum reinforcement learning, ITG separately teaches the model how to identify the preference units most useful for the query and how to exploit the identified units for generation, which together explain its consistent advantage over even the strongest baselines.

\subsection{Ablation Study}
\label{sec:ablation}
We conduct an ablation study on six LaMP tasks covering classification (LaMP-1, LaMP-2), rating prediction (LaMP-3), and open-ended generation (LaMP-4, LaMP-5, LaMP-7), with variants organized along the two pillars of our framework and reported in Table~\ref{tab:ablation}. For the preference profile, \textit{w/o Composite Units} keeps only elementary units, preventing the model from identifying combinations of preference modes. For the curriculum, \textit{SFT Identification} replaces Stage I reinforcement learning with supervised fine-tuning, using the highest-gain preference combination as the target while retaining the same Stage II; \textit{w/o Offline Cold-Start} trains both steps end-to-end under the live reward alone, \textit{w/o Online Refinement} retains the cold start but does not separately optimize the generation process, and \textit{w/o Curriculum} merges both reward signals into a single one-stage objective.

\begin{figure}[t]
    \centering
    \includegraphics[width=\columnwidth]{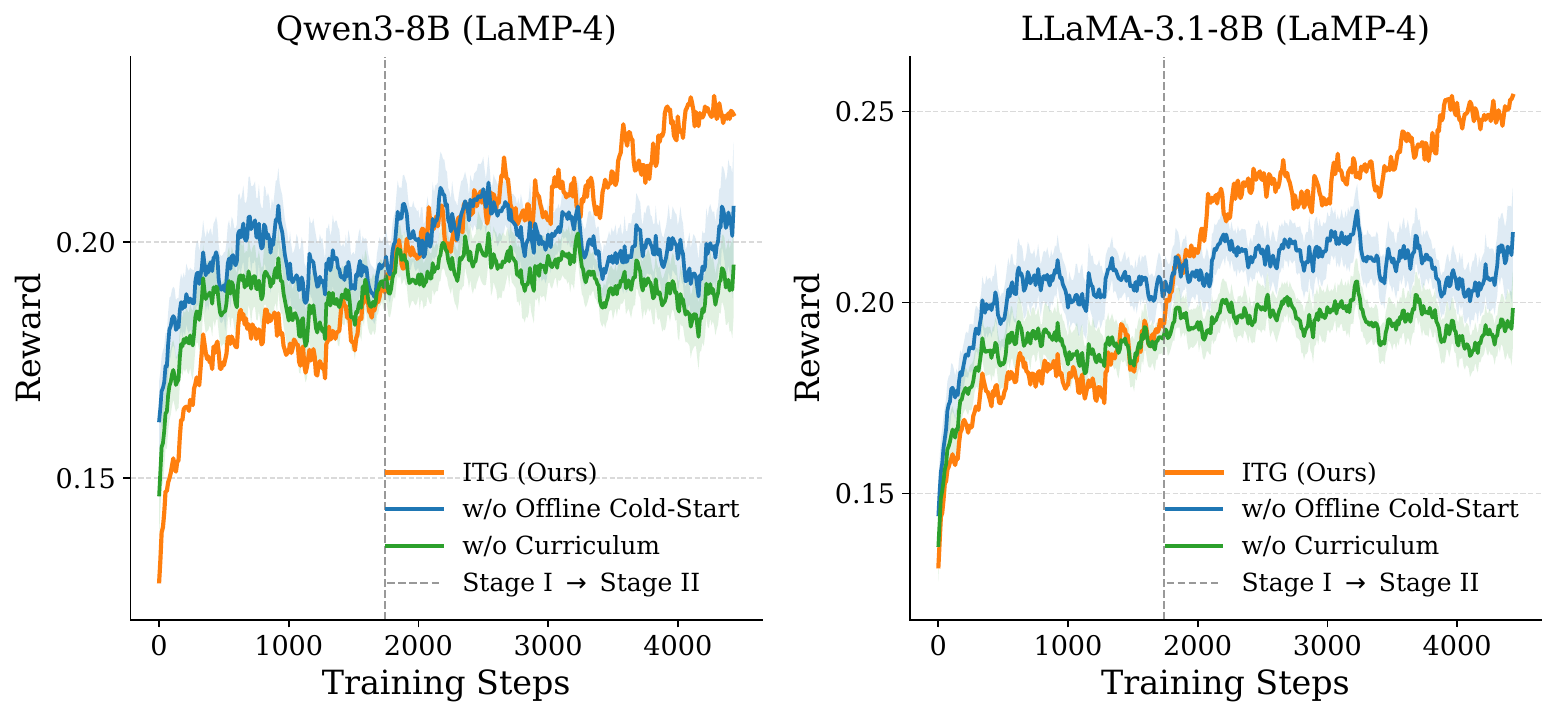}

\caption{Training reward curves of ITG and its curriculum variants on LaMP-4 under two backbones. The dashed vertical line marks the Stage I to Stage II transition.}
    \label{fig:training}
  
\end{figure}

As shown in Table~\ref{tab:ablation}, every variant underperforms the full model, confirming the contributions of both preference modeling and curriculum reinforcement learning. Notably, \textit{SFT Identification} falls short of ITG despite using the same offline utility signal and Stage II, indicating that merely imitating the highest-gain targets is insufficient for the model to truly acquire the ability to identify high-gain preference units on its own. The single-stage \textit{w/o Curriculum} variant likewise falls short, suggesting that decoupling identification from utilization alleviates reward coupling and credit assignment. Figure~\ref{fig:training} further shows that ITG improves steadily across both stages, whereas removing the cold start remains substantially lower and the single-stage variant eventually declines. Together, these results demonstrate that the staged structure and complementary reward signals enable more stable and effective learning.

\begin{figure}[t]
    \centering
    \includegraphics[width=\columnwidth]{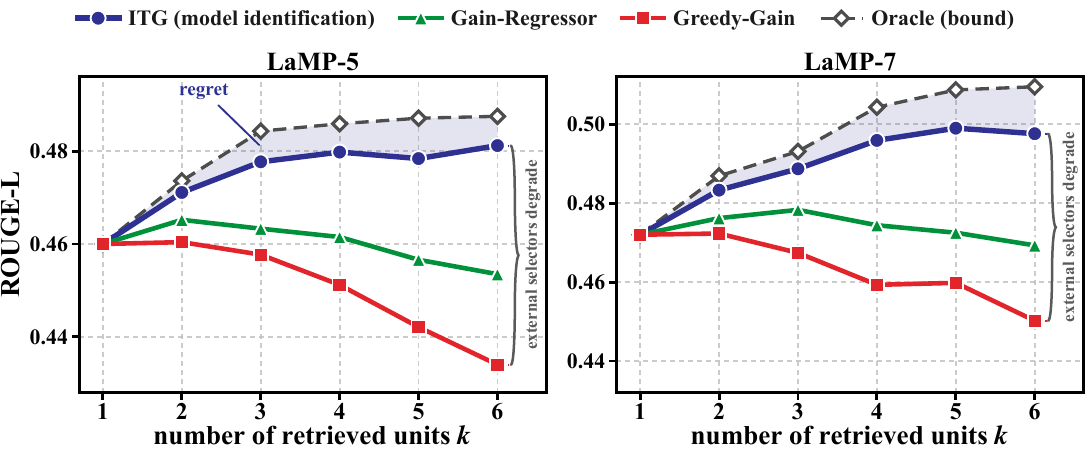}
    \caption{External selection vs. ITG’s model-based identification on LaMP-5 and LaMP-7 as $k$ grows.}
    \label{fig:selector}
  
\end{figure}

\subsection{External Selection vs. Model-Based Identification}
\label{sec:selector}
To demonstrate the usefulness of ITG's decoupled reasoning, we compare ITG with two variants operating on the same top-$k$ units retrieved by relevance, differing only in how they pick which units to use: \textit{Greedy-Gain} scores each unit by its individual gain $\Delta(q,c)$ and greedily keeps the highest-scoring ones, while \textit{Gain-Regressor} trains a regressor to predict each unit's gain and keeps the units it predicts to be most useful; both remain unit-wise, whereas only ITG identifies the subset itself. We further report a per-query \textit{Oracle}, the highest gain over all subsets, as an upper bound. All subsets are evaluated by trained ITG, with test labels used only for post-hoc oracle analysis. As shown in Figure~\ref{fig:selector}, on LaMP-5 and LaMP-7 the two variants first improve and then decline as $k$ grows, while ITG keeps tracking the oracle throughout. This shows that ITG can identify the jointly useful subset instead of stacking units in isolation, confirming that delegating the decision to the model itself rather than an external retriever is the right choice. This advantage is maintained across different values of $k$, demonstrating ITG's robustness to varying candidate set sizes.

\subsection{Robustness to the Reference Model}
\label{sec:robustness}
\begin{figure}[t]
  \centering
  \includegraphics[width=\columnwidth]{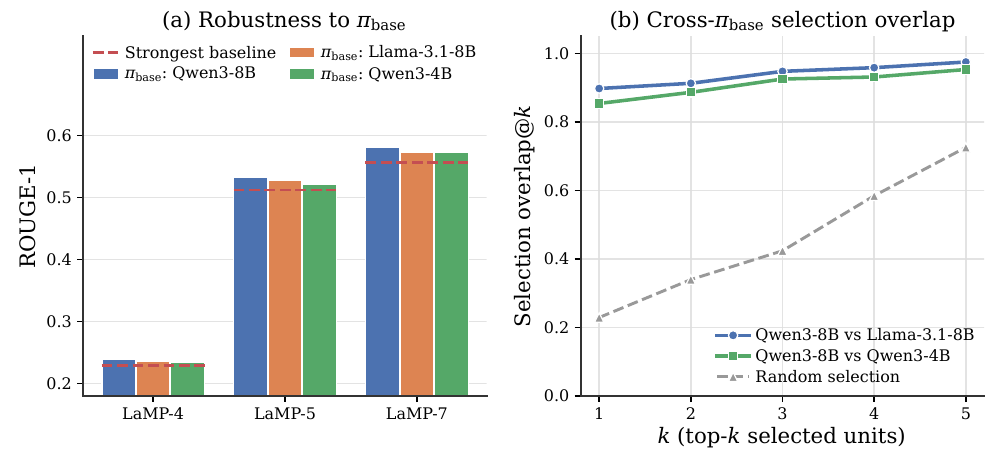}
  \caption{Robustness of ITG to $\pi_{\text{base}}$. (a) ROUGE-1 under three reference models versus the strongest baseline. (b) Top-$k$ overlap of the units selected on LaMP-5.}
  \label{fig:gain_robustness}
\end{figure}

Since the Stage~I reward is read from an offline gain table computed under a fixed reference model $\pi_{\text{base}}$, we examine whether ITG hinges on this particular choice. We recompute the gain table with the heterogeneous Llama-3.1-8B and the smaller Qwen3-4B, and retrain ITG with each table. As shown in Figure~\ref{fig:gain_robustness}(a), ROUGE-1 varies by only about 0.01 or less across the three reference models, and ITG surpasses the strongest baseline on LaMP-4, LaMP-5, and LaMP-7 in every case. Even a smaller reference model thus provides an effective training signal, indicating that the benefit of ITG does not depend on a specific $\pi_{\text{base}}$.

Figure~\ref{fig:gain_robustness}(b) further compares the preference units selected under different reference models on LaMP-5. Since Stage~I uses a group-normalized advantage, what matters is how units compare with one another rather than their absolute gains, so we measure their top-$k$ overlap. At $k=1$, the overlap with Qwen3-8B reaches 0.90 for Llama-3.1-8B and 0.85 for Qwen3-4B, compared with only 0.23 for random selection. The gap narrows as $k$ grows because random overlap rises quickly in a finite candidate pool, yet both curves remain well above the random baseline throughout. This demonstrates that preference utility gain captures a notion of usefulness largely shared across reference models.

\subsection{Inference Efficiency}

As shown in Table~\ref{tab:efficiency}, ITG introduces only a small inference overhead while achieving substantially better personalization performance. The overhead mainly comes from its lightweight identification stage, which outputs a compact preference-unit index, while the final generation stage produces a comparable number of tokens to standard RAG. Importantly, the utility gain estimation is fully conducted offline during training preparation and introduces no additional computation during inference. Compared with thinking-based inference, ITG avoids lengthy chain-of-thought generation and achieves substantially lower latency. Compared with efficient personalization methods such as OPPU, ITG maintains comparable inference efficiency without requiring user-specific PEFT adaptation, providing scalable personalization. Overall, ITG achieves a better trade-off between personalization performance and inference efficiency.

\begin{table}[h]
\centering

\resizebox{\columnwidth}{!}{%
\begin{tabular}{llcrrrcrrr}
\toprule
\multirow{2}{*}{Model} & \multirow{2}{*}{Method} & \multirow{2}{*}{Stage} & \multicolumn{3}{c}{LaMP-5} & \multicolumn{3}{c}{LaMP-7} \\
\cmidrule(lr){4-6} \cmidrule(lr){7-9}
& & & Avg Tok. & Lat. (s) & R-1 & Avg Tok. & Lat. (s) & R-1 \\
\midrule
\multirow{6}{*}{Qwen3-8B}
& CFRAG   & Gen. & 22.40 & 0.1583 & 0.4698 & 30.26 & 0.0427 & 0.4646 \\
& Think & Gen. & 729.05   & 0.7354    & 0.4721 & 623.92    & 0.5543    & 0.4794 \\
& OPPU  & Gen. & 20.45    & 0.2621    & 0.5082 & 27.34    & 0.1379    & 0.5440 \\
\cmidrule(lr){2-9}
& \multirow{2}{*}{Ours} & Identify & 6.75  & \multirow{2}{*}{0.3035} & \multirow{2}{*}{0.5323} & 6.68  & \multirow{2}{*}{0.1529} & \multirow{2}{*}{0.5811} \\
& & Gen.                          & 17.50 &                        &                     & 38.92 &                        &                     \\
\midrule
\multirow{6}{*}{Llama3.1-8B}
& CFRAG & Gen. & 22.80 & 0.1542 & 0.4614 & 32.43 & 0.0594 & 0.3389 \\
& Think         & Gen. & 425.13    & 0.6794    & 0.4739 & 325.69    & 0.4663    & 0.3561 \\
& OPPU          & Gen. & 21.82    & 0.2136    & 0.5003 & 28.57    &   0.0645  & 0.5624 \\
\cmidrule(lr){2-9}
& \multirow{2}{*}{Ours} & Identify & 5.94  & \multirow{2}{*}{0.2512} & \multirow{2}{*}{0.5285} & 6.08  & \multirow{2}{*}{0.0842} & \multirow{2}{*}{0.5904} \\
& & Gen.                          & 16.37 &                        &                     & 29.06 &                        &                     \\
\bottomrule
\end{tabular}%
}
\caption{Inference efficiency on LaMP-5 and LaMP-7. Token counts are measured per inference call, while latency is measured per query to obtain the final response.}
\label{tab:efficiency}
\end{table}

\section{Conclusion}
In this paper, we propose \textsc{ITG} (\emph{Identify Then Generate}), which trains the LLM to identify and exploit user preferences rather than passively consuming context handed to it by an external retriever. ITG first reorganizes a user's history into multi-granularity preference units, then scores each unit by its preference utility gain to characterize the non-additive joint utility among preferences, and finally follows a decoupled two-stage curriculum reinforcement learning scheme that separately teaches the model how to identify the most useful units and how to exploit them for generation. This turns the LLM from a passive receiver into an active participant in personalization, addressing the mismatch where relevance-based selection departs from actual utility. This perspective highlights that effective personalization requires both retrieving relevant history and reasoning over its preference signals. By decoupling identification from generation, ITG also provides a clearer training signal for each stage and enables more effective preference utilization. Experiments on LaMP show that ITG consistently outperforms baselines with a favorable performance–efficiency trade-off.

\section*{Acknowledgments}
This work was supported in part by the National Natural Science
Foundation of China (Grant Nos. U23B2031, 62606148, 62572451,
and 62402159), the China Postdoctoral Science Foundation
(Certificate Number: 2026M800856), and the Fundamental
Research Funds for the Central Universities
(Grant No. JZ2026HGTS0227).

\bibliography{aaai2027}

@article{survey1,
  title={A survey of personalized large language models: Progress and future directions},
  author={Liu, Jiahong and Qiu, Zexuan and Li, Zhongyang and Dai, Quanyu and Yu, Wenhao and Zhu, Jieming and Hu, Minda and Yang, Menglin and Chua, Tat-Seng and King, Irwin},
  journal={arXiv preprint arXiv:2502.11528},
  year={2025}
}

@inproceedings{lamp,
  title={Lamp: When large language models meet personalization},
  author={Salemi, Alireza and Mysore, Sheshera and Bendersky, Michael and Zamani, Hamed},
  booktitle={Proceedings of the 62nd Annual Meeting of the Association for Computational Linguistics (Volume 1: Long Papers)},
  pages={7370--7392},
  year={2024}
}

@inproceedings{Memweaver,
  title={Memweaver: A hierarchical memory from textual interactive behaviors for personalized generation},
  author={Yu, Shuo and Cheng, Mingyue and Wang, Daoyu and Liu, Qi and Liu, Zirui and Guo, Ze and Tao, Xiaoyu},
  booktitle={Proceedings of the ACM Web Conference 2026},
  pages={6920--6931},
  year={2026}
}

@inproceedings{ROPG,
  title={Optimization methods for personalizing large language models through retrieval augmentation},
  author={Salemi, Alireza and Kallumadi, Surya and Zamani, Hamed},
  booktitle={Proceedings of the 47th International ACM SIGIR Conference on Research and Development in Information Retrieval},
  pages={752--762},
  year={2024}
}

@inproceedings{survey2,
  title={Personalized generation in large model era: A survey},
  author={Xu, Yiyan and Zhang, Jinghao and Salemi, Alireza and Hu, Xinting and Wang, Wenjie and Feng, Fuli and Zamani, Hamed and He, Xiangnan and Chua, Tat-Seng},
  booktitle={Proceedings of the 63rd Annual Meeting of the Association for Computational Linguistics (Volume 1: Long Papers)},
  pages={24607--24649},
  year={2025}
}

@inproceedings{CFRAG,
  title={Retrieval augmented generation with collaborative filtering for personalized text generation},
  author={Shi, Teng and Xu, Jun and Zhang, Xiao and Zang, Xiaoxue and Zheng, Kai and Song, Yang and Li, Han},
  booktitle={Proceedings of the 48th International ACM SIGIR Conference on Research and Development in Information Retrieval},
  pages={1294--1304},
  year={2025}
}

@inproceedings{BGE,
  author       = {Jianlyu Chen and
                  Shitao Xiao and
                  Peitian Zhang and
                  Kun Luo and
                  Defu Lian and
                  Zheng Liu},
  title        = {M3-Embedding: Multi-Linguality, Multi-Functionality, Multi-Granularity
                  Text Embeddings Through Self-Knowledge Distillation},
  booktitle    = {Findings of the Association for Computational Linguistics, {ACL} 2024,
                  Bangkok, Thailand and virtual meeting, August 11-16, 2024},
  series       = {Findings of {ACL}},
  volume       = {{ACL} 2024},
  pages        = {2318--2335},
  publisher    = {Association for Computational Linguistics},
  year         = {2024},
}

@article{BM25,
  title={Okapi at TREC},
  author={Robertson, Stephen Edward and Walker, Steve and Jones, Susan and Hancock-Beaulieu, Micheline M and Gatford, Mike and others},
  year={1994},
  publisher={British Library Board}
}

@article{Memory-r1,
  title={Memory-r1: Enhancing large language model agents to manage and utilize memories via reinforcement learning},
  author={Yan, Sikuan and Yang, Xiufeng and Huang, Zuchao and Nie, Ercong and Ding, Zifeng and Li, Zonggen and Ma, Xiaowen and Bi, Jinhe and Kersting, Kristian and Pan, Jeff Z and others},
  journal={arXiv preprint arXiv:2508.19828},
  year={2025}
}

@article{qwen3,
  title={Qwen3 technical report},
  author={Yang, An and Li, Anfeng and Yang, Baosong and Zhang, Beichen and Hui, Binyuan and Zheng, Bo and Yu, Bowen and Gao, Chang and Huang, Chengen and Lv, Chenxu and others},
  journal={arXiv preprint arXiv:2505.09388},
  year={2025}
}

@article{llama3,
  title={The llama 3 herd of models},
  author={Grattafiori, Aaron and Dubey, Abhimanyu and Jauhri, Abhinav and Pandey, Abhinav and Kadian, Abhishek and Al-Dahle, Ahmad and Letman, Aiesha and Mathur, Akhil and Schelten, Alan and Vaughan, Alex and others},
  journal={arXiv preprint arXiv:2407.21783},
  year={2024}
}

@inproceedings{rouge,
  title={Rouge: A package for automatic evaluation of summaries},
  author={Lin, Chin-Yew},
  booktitle={Text summarization branches out},
  pages={74--81},
  year={2004}
}

@inproceedings{RAG1,
  title={RECAP: Retrieval-enhanced context-aware prefix encoder for personalized dialogue response generation},
  author={Liu, Shuai and Cho, Hyundong and Freedman, Marjorie and Ma, Xuezhe and May, Jonathan},
  booktitle={Proceedings of the 61st Annual Meeting of the Association for Computational Linguistics (Volume 1: Long Papers)},
  pages={8404--8419},
  year={2023}
}

@inproceedings{RAG2,
 author = {Zhuang, Yuchen and Sun, Haotian and Yu, Yue and Qiang, Rushi and Wang, Qifan and Zhang, Chao and Dai, Bo},
 booktitle = {Advances in Neural Information Processing Systems},
 pages = {100783--100815},
 title = {HYDRA: Model Factorization Framework for Black-Box LLM Personalization},
 volume = {37},
 year = {2024}
}

@inproceedings{OPPU,
  title={Democratizing large language models via personalized parameter-efficient fine-tuning},
  author={Tan, Zhaoxuan and Zeng, Qingkai and Tian, Yijun and Liu, Zheyuan and Yin, Bing and Jiang, Meng},
  booktitle={Proceedings of the 2024 Conference on Empirical Methods in Natural Language Processing},
  pages={6476--6491},
  year={2024}
}

@article{recent,
  title={Optimizing User Profiles via Contextual Bandits for Retrieval-Augmented LLM Personalization},
  author={Du, Linfeng and Yuan, Ye and Zhao, Zichen and Lyu, Fuyuan and Penaloza, Emiliano and Chen, Xiuying and Sun, Zipeng and Kang, Jikun and Charlin, Laurent and Liu, Xue and others},
  journal={arXiv preprint arXiv:2601.12078},
  year={2026}
}

@inproceedings{one4all1,
  title={Personalized LoRA for human-centered text understanding},
  author={Zhang, You and Wang, Jin and Yu, Liang-Chih and Xu, Dan and Zhang, Xuejie},
  booktitle={Proceedings of the AAAI Conference on Artificial Intelligence},
  volume={38},
  number={17},
  pages={19588--19596},
  year={2024}
}

@inproceedings{one4all2,
  title={Personalized large language models},
  author={Wo{\'z}niak, Stanis{\l}aw and Koptyra, Bart{\l}omiej and Janz, Arkadiusz and Kazienko, Przemys{\l}aw and Koco{\'n}, Jan},
  booktitle={2024 IEEE International Conference on Data Mining Workshops (ICDMW)},
  pages={511--520},
  year={2024},
  organization={IEEE}
}

@article{value1,
  title={Greats: Online selection of high-quality data for llm training in every iteration},
  author={Wang, Jiachen T and Wu, Tong and Song, Dawn and Mittal, Prateek and Jia, Ruoxi},
  journal={Advances in Neural Information Processing Systems},
  volume={37},
  pages={131197--131223},
  year={2024}
}

@inproceedings{value2,
  title={Data shapley in one training run},
  author={Wang, Jiachen Tianhao and Mittal, Prateek and Song, Dawn and Jia, Ruoxi},
  booktitle={International conference on learning representations},
  volume={2025},
  pages={12358--12395},
  year={2025}
}

@inproceedings{proper,
  title={Proper: A progressive learning framework for personalized large language models with group-level adaptation},
  author={Zhang, Linhai and Wu, Jialong and Zhou, Deyu and He, Yulan},
  booktitle={Proceedings of the 63rd Annual Meeting of the Association for Computational Linguistics (Volume 1: Long Papers)},
  pages={16399--16411},
  year={2025}
}

@article{DPO,
  title={Direct preference optimization: Your language model is secretly a reward model},
  author={Rafailov, Rafael and Sharma, Archit and Mitchell, Eric and Ermon, Stefano and Manning, Christopher D and Finn, Chelsea},
  journal={arXiv preprint arXiv:2305.18290},
  year={2023}
}

@article{GRPO,
  title={Deepseekmath: Pushing the limits of mathematical reasoning in open language models},
  author={Shao, Zhihong and Wang, Peiyi and Zhu, Qihao and Xu, Runxin and Song, Junxiao and Bi, Xiao and Zhang, Haowei and Zhang, Mingchuan and Li, YK and Wu, Yang and others},
  journal={arXiv preprint arXiv:2402.03300},
  year={2024}
}

@inproceedings{aaai,
  title={Personalize before retrieve: Llm-based personalized query expansion for user-centric retrieval},
  author={Zhang, Yingyi and Jia, Pengyue and Xu, Derong and Wen, Yi and Li, Xianneng and Wang, Yichao and Zhang, Wenlin and Li, Xiaopeng and Gan, Weinan and Guo, Huifeng and others},
  booktitle={Proceedings of the AAAI Conference on Artificial Intelligence},
  volume={40},
  number={19},
  pages={16406--16414},
  year={2026}
}

@article{leiguo1,
  title={Reinforcement learning-enhanced shared-account cross-domain sequential recommendation},
  author={Guo, Lei and Zhang, Jinyu and Chen, Tong and Wang, Xinhua and Yin, Hongzhi},
  journal={IEEE Transactions on Knowledge and Data Engineering},
  volume={35},
  number={7},
  pages={7397--7411},
  year={2023},
  publisher={IEEE}
}

@inproceedings{yuwang1,
  title={Intent representation learning with large language model for recommendation},
  author={Wang, Yu and Sang, Lei and Zhang, Yi and Zhang, Yiwen},
  booktitle={Proceedings of the 48th International ACM SIGIR Conference on Research and Development in Information Retrieval},
  pages={1870--1879},
  year={2025}
}

@article{yuwang2,
  title={{MLLMRec-R1}: Incentivizing reasoning capability in large language models for multimodal sequential recommendation},
  author={Wang, Yu and Yang, Yonghui and Wu, Le and Wu, Jiancan and Xu, Hefei and Lin, Hui},
  journal={arXiv preprint arXiv:2603.06243},
  year={2026}
}

@article{leiguo2,
  title={{DA-DAN}: A dual adversarial domain adaption network for unsupervised non-overlapping cross-domain recommendation},
  author={Guo, Lei and Liu, Hao and Zhu, Lei and Guan, Weili and Cheng, Zhiyong},
  journal={ACM Transactions on Information Systems},
  volume={42},
  number={2},
  pages={1--27},
  year={2024},
  publisher={ACM}
}

\end{document}